\documentclass[11pt,a4paper]{article}

\usepackage[T1]{fontenc}
\usepackage[utf8]{inputenc}
\usepackage{lmodern}
\usepackage[margin=2.5cm]{geometry}
\usepackage{amsmath,amssymb,amsthm}
\usepackage{booktabs}
\usepackage{tabularx}
\usepackage{enumitem}
\usepackage{microtype}
\usepackage[dvipsnames]{xcolor}
\usepackage[colorlinks=true,linkcolor=MidnightBlue,citecolor=MidnightBlue,urlcolor=MidnightBlue]{hyperref}

\newtheorem{theorem}{Theorem}[section]
\newtheorem{proposition}[theorem]{Proposition}

\newtheorem{corollary}[theorem]{Corollary}
\theoremstyle{definition}
\newtheorem{definition}[theorem]{Definition}

\theoremstyle{remark}

\ExplSyntaxOn
\tl_new:N \l__note_lean_tl
\NewDocumentCommand \lean { m }
  {
    \tl_set:Nx \l__note_lean_tl { \tl_to_str:n {#1} }
    \use:x
      {
        \exp_not:N \tl_replace_all:Nnn \exp_not:N \l__note_lean_tl
          { \c_underscore_str } { \c_underscore_str \exp_not:N \allowbreak }
      }
    \tl_replace_all:Nnn \l__note_lean_tl { . } { . \allowbreak }
    \texttt { \l__note_lean_tl }
  }
\ExplSyntaxOff
\newcolumntype{Y}{>{\raggedright\arraybackslash}X}
\newcommand{\repo}{https://github.com/tdiethe/optimal-continual-learning}
\newcommand{\leanfile}[1]{\href{\repo/blob/main/lean/OptimalCL/#1.lean}{\texttt{#1.lean}}}

\newcommand{\SAT}{\mathrm{SAT}}
\newcommand{\Q}{\mathcal{Q}}
\newcommand{\C}{\mathcal{C}}
\newcommand{\A}{\mathcal{A}}
\newcommand{\I}{\mathcal{I}}
\newcommand{\Ath}{\hat{A}_\theta}
\newcommand{\AI}{\hat{A}_I}
\newcommand{\Phat}{\hat{P}}
\newcommand{\symdiff}{\mathbin{\triangle}}
\newcommand{\NP}{\mathsf{NP}}
\newcommand{\Ptime}{\mathsf{P}}

\title{Optimal continual learning, revisited:\\[2pt]
\large a machine-checked audit of \emph{Optimal Continual Learning has Perfect Memory and is
NP-hard}, and what it means in practice}
\author{Jeremias Knoblauch \and Tom Diethe}
\date{\today\\[4pt]\small Companion note to \url{\repo}}

\begin{document}
\maketitle

\begin{abstract}
We formalised the definitions and results of our ICML 2020 paper~\cite{KHD20} in
Lean~4 with Mathlib and checked every proof. Under the paper's Definition~5, an optimal continual
learning (CL) algorithm exists if and only if the tasks' solution sets have the finite intersection
property. As a result, the hardness results (Lemma~2, Theorem~1, Corollary~1, Example~1) are
vacuous or trivial. Independently, the memory results (Theorem~2, Corollary~2) are false: we give
a counterexample in which an optimal algorithm exists. Under a natural repair, \emph{weak
optimality}, we prove that both claims of the title hold for an expressive task class (Boolean
clauses): every weakly optimal algorithm decides SAT, and every one needs $2^n - O(n)$ bits of
state. Both claims fail for structured classes such as intervals. The practical message is that
the computational hardness of optimal CL is inherited from the offline multi-task problem, while
the real price of learning sequentially is \emph{memory}. How much memory is needed depends on
the structure of the family of feasible sets, not on the number of tasks.
\end{abstract}

\tableofcontents

\section{Introduction}

This note documents the two changes merged into the
\href{\repo}{\texttt{optimal-continual-learning}} repository and draws out their practical
consequences.

\begin{enumerate}[label=\textbf{PR~\#\arabic*}, leftmargin=*, itemsep=2pt]
  \item A claim-by-claim audit of~\cite{KHD20}: a Lean formalisation of the setting, verdicts,
    counterexamples and repairs (Sections~\ref{sec:audit} and~\ref{sec:repairs}).
  \item An answer to the question \emph{``is the title correct?''}, together with new
    machine-checked theorems on hardness and memory under the repaired definition
    (Section~\ref{sec:title}).
\end{enumerate}

A later change formalises how memory must grow with the number of tasks
(Section~\ref{sec:horizon}, \leanfile{Horizon}). Section~\ref{sec:implications} discusses
practical implications and Section~\ref{sec:erratum} lists suggested corrections to the paper.

\paragraph{What is machine-checked.} Every theorem below that carries a Lean name (in
\lean{typewriter}) is proved in Lean~4 (v4.36.0) with Mathlib~\cite{mathlib,lean4}. The
development contains no \lean{sorry}, and every result depends only on Lean's standard axioms
(\lean{propext}, \lean{Classical.choice}, \lean{Quot.sound}). Mathlib has no theory of complexity
classes. Statements about $\Ptime$, $\NP$ and running times are therefore argued informally and
flagged as \emph{not formalised}; the logical reductions behind them are formalised. To reproduce
the checks:
\begin{center}
\texttt{cd lean \&\& lake exe cache get \&\& lake build}
\end{center}

\section{Setting}\label{sec:setting}

We follow the notation of~\cite{KHD20}. Its proofs never use the structure of the space of task
distributions $\mathcal{P}(\mathcal{X}\times\mathcal{Y})$, so the formalisation keeps it abstract.

\begin{definition}[Setting]
A \emph{setting} consists of a parameter space $\Theta$, a task space $P$, a binary criterion
$\C:\Theta\times P\to\{0,1\}$ and a class $\Q\subseteq P$ of admissible tasks. For a task $\Phat$
let $\SAT(\Phat)=\{\theta:\C(\theta,\Phat)=1\}$, and let $\SAT_\Q=\{\SAT(\Phat):\Phat\in\Q\}$.
For a finite task sequence (a \emph{history}) $H=(\Phat_1,\dots,\Phat_t)$, write
\[
  \SAT(H)=\SAT_{1:t}=\bigcap_{i\le t}\SAT(\Phat_i),\qquad \SAT(\varnothing)=\Theta .
\]
$H$ is \emph{admissible} if every $\Phat_i\in\Q$.
\end{definition}

\begin{definition}[CL algorithm; Definition~3 of~\cite{KHD20}]
A CL algorithm $\A=(\Ath,\AI,\theta_0,I_0)$ with information space $\I$ updates
\[
  \theta_t=\Ath(\theta_{t-1},I_{t-1},\Phat_t),\qquad I_t=\AI(\theta_t,I_{t-1},\Phat_t).
\]
We write $\A(H)=(\theta_t,I_t)\in\Theta\times\I$ for the \emph{state} after history $H$.
\end{definition}

\begin{definition}[Optimality; Definition~5 of~\cite{KHD20}]\label{def:opt}
$\A$ is \emph{optimal} if
\begin{enumerate}[label=(\roman*)]
  \item $\theta_t\in\SAT_{1:t}$ for every admissible history $(\Phat_1,\dots,\Phat_t)$; and
  \item $\Ath(\theta',I',\Phat)=\Ath(\theta',I',\hat Q)$ and $\AI(\theta',I',\Phat)=\AI(\theta',I',\hat Q)$
    whenever $\Phat,\hat Q\in\Q$ and $\SAT(\Phat)=\SAT(\hat Q)$.
\end{enumerate}
\end{definition}

\begin{definition}[Weak optimality; not in~\cite{KHD20}]\label{def:weak}
$\A$ is \emph{weakly optimal} if (ii) holds and
\begin{enumerate}[label=(\roman*$'$)]
  \item $\theta_t\in\SAT_{1:t}$ for every admissible history with $\SAT_{1:t}\neq\varnothing$.
\end{enumerate}
\end{definition}

Optimal algorithms are weakly optimal (\lean{Optimal.weaklyOptimal}). Weak optimality formalises
``never forget unless forced to''. It is the reading under which the paper's search-to-decision
arguments become meaningful.

\section{The audit (PR \#1)}\label{sec:audit}

\subsection{Root cause: Definition~5 forces the finite intersection property}

\begin{theorem}[\lean{exists_optimal_iff_fip}, \lean{Optimal.fip}]\label{thm:fip}
An optimal CL algorithm exists if and only if $\SAT_\Q$ has the \emph{finite intersection
property} (FIP): $\SAT(H)\neq\varnothing$ for every admissible history $H$.
\end{theorem}

\begin{proof}
Necessity: by~(i), $\theta_t\in\SAT(H)$. Sufficiency: the \emph{history algorithm}
(\lean{historyAlg}) stores $I_t=(\SAT(\Phat_1),\dots,\SAT(\Phat_t))$ and outputs a point of
their intersection, chosen by the axiom of choice. It depends on $\Phat$ only through
$\SAT(\Phat)$, so~(ii) holds.
\end{proof}

Two tasks with disjoint solution sets therefore rule out optimal algorithms altogether. Two data
sets with contradictory labels are an example. This one observation drives most of the verdicts
below.

\subsection{The hardness half}

\begin{itemize}[leftmargin=*]
\item \textbf{Lemma~2 / Supp.~Cor.~1 are true but trivial} (\lean{lemma2_as_stated}). For an
  optimal algorithm, $A\cap B\neq\varnothing$ for \emph{every} instance $A\in\SAT_\cap$,
  $B\in\SAT_\Q$. The decision problem that optimal CL is claimed to solve always has the same
  answer.
\item \textbf{Supp.~Prop.~1 assumes its conclusion} (\lean{prop1_as_stated}). Its proof posits
  a solver $f$ with $f(A,B)\in A\cap B$ on \emph{all} instances, so every instance is non-empty.
  The correct search-to-decision reduction uses a solver that is correct on feasible instances,
  \emph{plus a membership test} (\lean{prop1_repaired}).
\item \textbf{Theorem~1, Corollary~1 and Example~1 are vacuous.} Both families in Theorem~1
  contain disjoint sets. Two distinct points are disjoint polytopes, and the tropical
  hypersurfaces of $\max(x_0,0)$ and $\max(x_0,1)$ are the disjoint hyperplanes $x_0=0$ and
  $x_0=1$. By Theorem~\ref{thm:fip}, no optimal algorithm exists under the hypotheses
  (\lean{theorem1_vacuous_polytopes}, \lean{theorem1_vacuous_tropical},
  \lean{corollary1_vacuous}). In Example~1 (linear models, $\varepsilon$-tube criterion), the
  one-point data sets $\{(e_0,0)\}$ and $\{(e_0,2\varepsilon+1)\}$ have disjoint solution sets
  (\lean{example1_no_optimal}).
\item \textbf{Supp.~Lemma~1 (``iff'') fails in the ``if'' direction} (\lean{suppLemma1_if_fails}).
  Solving the $T$ optimisation instances gives condition~(i) only, not~(ii).
\item \textbf{Complexity remarks (not formalised).} Deciding whether polytopes intersect is a
  linear feasibility problem, solvable in polynomial time~\cite{Kha79}. The results of
  Tiwary~\cite{Tiw08} concern \emph{computing} facet or vertex descriptions, not deciding
  emptiness. So the polytope case of Theorem~1 is false unless $\Ptime=\NP$, and Example~1 is in
  $\Ptime$ under weak optimality (store the data, solve an LP). Theobald~\cite{The06} shows that
  deciding non-emptiness of an intersection of tropical hypersurfaces is $\NP$-hard when the number
  of hypersurfaces is part of the input. With explicit encodings, this part of Theorem~1 survives
  under weak optimality.
\item \textbf{Lemma~1 is correct} (\lean{lemma1}, \lean{lemma1_converse}), and so is Supp.~Prop.~2
  (\lean{prop2}). Lemma~1 is a \emph{logical} equivalence, however. Using it to transfer
  \emph{computational} claims also needs efficient maps $\Phat\mapsto\SAT(\Phat)$ and back, which
  the paper does not discuss.
\end{itemize}

\subsection{The memory half}

Let $S(\theta)=\{A\in\SAT_\Q:\theta\in A\}$ and $E(\theta)=\bigcap S(\theta)$ (Definition~8).

\begin{itemize}[leftmargin=*]
\item \textbf{Lemma~3 is false.} Its proof reads $\theta'\in E(\theta)$ as ``$\theta'\in A\iff
  \theta\in A$ for all $A\in\SAT_\Q$''. Only ``$\Leftarrow$'' follows, so
  $E(\theta)=\{\theta':S(\theta)\subseteq S(\theta')\}$ is an up-set of a preorder, not an
  equivalence class. For $\Theta=\{0,1\}$ and $\SAT_\Q=\{\Theta,\{0\}\}$ we get $E(1)=\Theta$
  and $E(0)=\{0\}$, and all three bullets fail (\lean{lemma3_bullet1_false},
  \lean{lemma3_bullet2_false}, \lean{lemma3_bullet3_false}). An optimal algorithm exists here
  ($\theta_t\equiv0$, \lean{nested_optimal}), so this is not a vacuity artefact. All three bullets
  hold for the genuine classes $[\theta]=\{\theta':S(\theta')=S(\theta)\}$
  (\lean{Setting.cls_mem_iff}, \lean{Setting.cls_disjoint}, \lean{Setting.cls_subset_or_disjoint}).
\item \textbf{Lemma~4 is true but trivial} (\lean{lemma4_as_stated}). Under the FIP, $h\equiv\Theta$
  is a ``Decision Problem Oracle set'', so Lemma~4 gives no memory lower bound. Under weak
  optimality it is false (\lean{clampAlg_no_decisionOracle}, Section~\ref{sec:intervals}).
\item \textbf{Theorem~2 and Corollary~2 are false} (\lean{theorem2_counterexample},
  \lean{corollary2_counterexample}). Take $\Theta=\Q=\mathbb{N}$ with $\SAT(n)=[n,\infty)$. Let
  the algorithm carry no information ($\I$ a singleton) and update
  \[
    \theta_0=0,\qquad \theta_t=\begin{cases}\theta_{t-1}&\text{if } n_t<\theta_{t-1},\\
    2n_t+2&\text{otherwise.}\end{cases}
  \]
  It is optimal, since $\theta_t>\max_{i\le t}n_i$. Assumptions~1--4 hold, and minimal
  representations exist and are non-empty. Yet the histories $(a,a)$ and $(a,a+1)$ both end in
  state $2a+2$, while $a\in\SAT_{1:2}$ for the first and $a\notin\SAT_{1:2}$ for the second.
  So no decoder $h$ can satisfy $\SAT_{1:t}\supseteq h(\theta_t,I_t)\supseteq F\cap\SAT_{1:t}$
  for any non-empty $F$; that is, perfect memory in the sense of Definition~11 fails under both
  readings of its quantifier. The proofs break where the oracle property, which concerns single
  sets $A\in\SAT_\Q$, is applied to the intersection $E(\theta)$, and where
  $C_t\cap E(\theta)\neq\varnothing$ is turned into $\theta\in C_t$.
\item \textbf{Example~2 is vacuous} (\lean{singletons_no_optimal}). $E(\theta)=\{\theta\}\in
  \SAT_\Q$ for all $\theta$ puts disjoint singletons into $\SAT_\Q$.
\end{itemize}

\subsection{Summary of verdicts}

\begin{center}
\small
\begin{tabularx}{\linewidth}{@{}l l Y@{}}
\toprule
Paper statement & Verdict & Lean \\
\midrule
Lemma 1 (and converse) & correct & \lean{lemma1}, \lean{lemma1_converse} \\
Supp.\ Prop.\ 2 & correct & \lean{prop2} \\
Supp.\ Prop.\ 1 & assumes conclusion; repairable & \lean{prop1_as_stated}, \lean{prop1_repaired} \\
Lemma 2 / Supp.\ Cor.\ 1 & true but trivial & \lean{lemma2_as_stated}, \lean{lemma2_repaired} \\
Supp.\ Lemma 1 & ``if'' direction false & \lean{suppLemma1_if_fails} \\
Theorem 1, Corollary 1 & vacuous & \lean{theorem1_vacuous_polytopes}, \lean{theorem1_vacuous_tropical}, \lean{corollary1_vacuous} \\
Example 1 & vacuous; in $\Ptime$ after repair & \lean{example1_no_optimal} \\
Lemma 3 & false; true for genuine classes & \lean{lemma3_bullet1_false} (etc.), \lean{Setting.cls_disjoint} \\
Lemma 4 & true but trivial & \lean{lemma4_as_stated} \\
Theorem 2, Corollary 2 & false & \lean{theorem2_counterexample}, \lean{corollary2_counterexample} \\
Example 2 & vacuous & \lean{singletons_no_optimal} \\
\bottomrule
\end{tabularx}
\end{center}

\section{Repairs (PRs \#1 and \#2)}\label{sec:repairs}

\subsection{Weak optimality is never vacuous}

\begin{proposition}[\lean{interAlg_weaklyOptimal}]\label{prop:interalg}
In every setting, the algorithm with $\I=2^\Theta$, $I_0=\Theta$, $I_t=I_{t-1}\cap\SAT(\Phat_t)$,
which outputs a point of $I_t$ when $I_t\neq\varnothing$ and keeps $\theta_{t-1}$ otherwise, is
weakly optimal.
\end{proposition}

The proof is the same as for Theorem~\ref{thm:fip}: the invariant is $I_t=\SAT_{1:t}$
(\lean{interAlg_run_snd}). Lemma~1 carries over to weak optimality (\lean{lemma1_weak}). Weak
optimality also turns the search-to-decision reduction into a real one.

\begin{proposition}[\lean{WeaklyOptimal.feasible_iff}, \lean{lemma2_repaired}]\label{prop:decide}
If $\A$ is weakly optimal and $H$ is admissible, then $\SAT(H)\neq\varnothing\iff\theta_{|H|}\in\SAT(H)$.
\end{proposition}

Checking the right-hand side requires evaluating $\C(\theta_{|H|},\Phat_i)$ on every past task.

\subsection{The state-separation theorem}

The following is the correct form of the paper's memory intuition.

\begin{theorem}[\lean{same_state_common_point}]\label{thm:sep}
Let $\A$ be weakly optimal and $H,H',G$ admissible with $\A(H)=\A(H')$. If $\SAT(H)\cap\SAT(G)\neq
\varnothing$ and $\SAT(H')\cap\SAT(G)\neq\varnothing$, then
$\SAT(H)\cap\SAT(H')\cap\SAT(G)\neq\varnothing$.
\end{theorem}

\begin{proof}
After $HG$ and $H'G$ the algorithm is in the same state, so it outputs the same $\theta$. By
(i$'$), $\theta\in\SAT(H)\cap\SAT(G)$ and $\theta\in\SAT(H')\cap\SAT(G)$.
\end{proof}

Call $H,H'$ \emph{separated} if some admissible task meets $\SAT(H)$ and $\SAT(H')$ but not
$\SAT(H)\cap\SAT(H')$.

\begin{corollary}[\lean{run_injOn_separated}, \lean{card_le_of_separated}]
For a weakly optimal $\A$, the map $H\mapsto\A(H)$ is injective on every family of pairwise
separated admissible histories. Hence $|\Theta\times\I|$ is at least the size of any such family.
\end{corollary}

Nested histories ($\SAT(H')\subseteq\SAT(H)$) are never separated, and an algorithm may merge
them. This is exactly what the counterexample to Theorem~2 does.

\subsection{Intervals: optimal CL without memory}\label{sec:intervals}

Let $\Theta=\mathbb{R}$ and let tasks be intervals $[a,b]$ with $a\le b$ (Example~1 with $d=1$, in
effect). No optimal algorithm exists (\lean{intervals_no_optimal}). The clamp update
\[
  \theta_t=\max\bigl(a_t,\min(\theta_{t-1},b_t)\bigr)
\]
with no information state is weakly optimal (\lean{clampAlg_weaklyOptimal}). If $\theta_{t-1}$
lies in $\SAT_{1:t-1}=[L,U]$ and $[L,U]\cap[a_t,b_t]\neq\varnothing$, the clamp lands in
$[\max(L,a_t),\min(U,b_t)]$. Its state does not determine $\SAT_{1:t}$: after $[0,2]$ and after
$[0,1]$ it is in the same state. Accordingly it violates Lemma~4 (\lean{clampAlg_no_decisionOracle})
and Definition~11 (\lean{clampAlg_not_perfectMemory}), even though $E(\theta)=\{\theta\}\in\SAT_\Q$,
which is the hypothesis of Example~2.

\section{Is the title correct? (PR \#2)}\label{sec:title}

\paragraph{Answer.} The title is not correct as a general claim, and the paper's arguments do not
prove it under the paper's definitions (Section~\ref{sec:audit}). Under weak optimality, both
halves are true for a natural, expressive task class and false for structured ones. A defensible
title would be: \emph{optimal continual learning can require perfect memory and can be NP-hard,
depending on the task class}. All results in this section are in~\leanfile{Title}
and~\leanfile{Horizon}.

\subsection{NP-hardness: clause tasks}

Let $\Theta=\{0,1\}^n$. A task is a clause $c$, a disjunction of literals $x_i=b$. Set
$\C(\theta,c)=1$ iff $\theta$ satisfies $c$, and admit all clauses (\lean{clauses}). A CNF formula
$\varphi=(c_1,\dots,c_m)$ is then a history, and $\SAT(\varphi)$ is its set of satisfying
assignments.

\begin{theorem}[\lean{clauses_sat_iff}, \lean{clauses_decide_sat}]\label{thm:sat}
Let $\A$ be any weakly optimal CL algorithm for clause tasks, and let $\theta_m$ be its output
after the clauses of $\varphi$. Then $\varphi(\theta_m)=1$ if and only if $\varphi$ is satisfiable.
\end{theorem}

\begin{proof}
This is Proposition~\ref{prop:decide} for the history $\varphi$. Evaluating $\varphi(\theta_m)$
takes linear time.
\end{proof}

\begin{corollary}[not formalised]
If some weakly optimal CL algorithm for clause tasks computes $\varphi\mapsto\theta_m$ in
polynomial time, then $\mathrm{SAT}\in\Ptime$. Equivalently, unless $\Ptime=\NP$, no weakly
optimal CL algorithm for clause tasks runs in polynomial time. The same holds with tasks
restricted to $3$-clauses.
\end{corollary}

\subsection{Perfect memory: expressive task classes}

\begin{definition}[\lean{Setting.Expressive}]
A setting is \emph{expressive} if every $A\subseteq\Theta$ equals $\SAT(H)$ for some admissible
history $H$.
\end{definition}

Clause tasks are expressive (\lean{clauses_expressive}): $A$ is the solution set of the CNF
$\bigwedge_{z\notin A}(x\neq z)$, where $x\neq z$ is the clause $\bigvee_i(x_i=\lnot z_i)$.

\begin{theorem}[\lean{comparable_of_run_eq}]\label{thm:chain}
In an expressive setting, if two admissible histories lead a weakly optimal algorithm to the same
state, then their solution sets are nested: $\SAT(H)\subseteq\SAT(H')$ or $\SAT(H')\subseteq\SAT(H)$.
\end{theorem}

\begin{proof}
Otherwise, pick $G$ with $\SAT(G)=\SAT(H)\symdiff\SAT(H')$. Then $G$ meets $\SAT(H)$ (in
$\SAT(H)\setminus\SAT(H')$) and $\SAT(H')$, but not $\SAT(H)\cap\SAT(H')$. This contradicts
Theorem~\ref{thm:sep}.
\end{proof}

\begin{theorem}[\lean{choose_le_card_states}, \lean{two_pow_le_card_states}]\label{thm:count}
In an expressive setting with $|\Theta|=N<\infty$, every weakly optimal algorithm satisfies
\[
  \binom{N}{\lfloor N/2\rfloor}\;\le\;|\Theta\times\I|,
  \qquad\text{hence}\qquad
  2^N\le (N+1)\,N\,|\I| .
\]
\end{theorem}

\begin{proof}
The $\lfloor N/2\rfloor$-subsets of $\Theta$ form an antichain (Sperner~\cite{Spe28}). Histories
realising them must reach pairwise distinct states by Theorem~\ref{thm:chain}. Moreover
$2^N=\sum_k\binom Nk\le(N+1)\binom N{\lfloor N/2\rfloor}$.
\end{proof}

So the information state carries at least $N-\log_2(N(N+1))$ bits. Storing $\SAT_{1:t}$ exactly
takes $N$ bits, which Proposition~\ref{prop:interalg} achieves. Optimal CL on an expressive
class therefore needs \emph{perfect memory up to $O(\log N)$ bits}. Theorem~\ref{thm:chain} rules out
only non-nested pairs, and nested histories can share a state (as in the counterexample to
Theorem~2). So this is perfect memory ``up to a chain'', not Definition~11 verbatim.

\begin{corollary}[\lean{clauses_memory}]\label{cor:clauses}
Every weakly optimal CL algorithm for clause tasks over $n$ variables satisfies
$2^{2^n}\le(2^n+1)\,2^n\,|\I|$, i.e.\ it needs at least $2^n-2n-1$ bits of state.
\end{corollary}

\begin{theorem}[\lean{title_clauses}]
For clause tasks over $n$ variables: weakly optimal algorithms exist; each of them decides SAT
(Theorem~\ref{thm:sat}); and each of them satisfies Corollary~\ref{cor:clauses}.
\end{theorem}

\subsection{How memory grows with the number of tasks}\label{sec:horizon}

Corollary~\ref{cor:clauses} uses histories with up to $2^n$ clauses. The practically relevant
question is how much memory is needed after $T$ tasks. Theorem~\ref{thm:chain} answers it
directly.

\begin{proposition}[\lean{clauses_horizon_injOn}, \lean{clauses_horizon_states}, \lean{clauses_horizon_card}, \lean{clauses_horizon_bits}]\label{prop:horizon}
For clause tasks over $n$ variables, a weakly optimal algorithm reaches at least
$\binom{2^n}{T}$ distinct states after exactly $T$ tasks, so $\binom{2^n}{T}\le2^n|\I|$. Hence,
for $T\le2^n$,
\[
  2^{nT}\;\le\;T^T\,2^n\,|\I|,\qquad\text{i.e.}\qquad
  \log_2|\I|\;\ge\;T\,(n-\log_2T)-n .
\]
\end{proposition}

\begin{proof}
For a $T$-subset $Z\subseteq\{0,1\}^n$, let $H_Z$ be the $T$ clauses $(x\neq z)_{z\in Z}$
(\lean{avoidAll}), so that $\SAT(H_Z)=\Theta\setminus Z$ (\lean{SATseq_avoidAll}). For
$Z\neq Z'$ with $|Z|=|Z'|$, the complements are not nested, so $\A(H_Z)\neq\A(H_{Z'})$ by
Theorem~\ref{thm:chain}. Finally, $N^T\le T^T\binom NT$ for $T\le N$
(\lean{pow_le_pow_mul_choose}): multiply the factorwise bounds $N(T-i)\le T(N-i)$ over
$i<T$, which gives $N^T\,T!\le T^T\,N(N-1)\cdots(N-T+1)=T^T\,T!\binom NT$.
\end{proof}

Replaying the $T$ clauses costs at most $T\,n\log_2 3$ bits, since each variable is absent,
positive or negative. For $T\le 2^{n/2}$ the lower bound is at least $Tn/2-n$. \emph{Replay is
therefore optimal up to a constant factor}, asymptotically about $2\log_2 3\approx3.2$.

\begin{corollary}[forced forgetting under a fixed budget; \lean{clauses_forced_forgetting}, \lean{clauses_forced_forgetting_bits}, \lean{not_weaklyOptimal_of_card_lt}]\label{cor:budget}
Let $\A$ be \emph{any} CL algorithm for clause tasks over $n$ variables, with no optimality
assumed. Suppose $2^n|\I|<\binom{2^n}{T}$, or, for $T\le2^n$, $T^T\,2^n\,|\I|<2^{nT}$. With
$|\I|\le2^B$, the second condition holds whenever $T(n-\log_2T)>n+B$. Then there is a
satisfiable clause sequence of length at most $T+2^n$ after which $\A$ outputs a parameter that
violates one of the clauses seen. In particular $\A$ is not weakly optimal.
\end{corollary}

\begin{proof}
By pigeonhole, two $T$-subsets $Z\neq Z'$ give the same state $\A(H_Z)=\A(H_{Z'})$. Let $G$ be the
at most $2^n$ clauses with $\SAT(G)=Z\symdiff Z'$. Both $H_ZG$ and $H_{Z'}G$ are satisfiable,
by a point of $Z'\setminus Z$ and of $Z\setminus Z'$ respectively. But
$\SAT(H_Z)\cap\SAT(H_{Z'})\cap\SAT(G)=\varnothing$, and $\A$ outputs the same $\theta$ after
$H_ZG$ and $H_{Z'}G$. So $\theta$ is infeasible for one of them (\lean{forgets_of_same_state}).
\end{proof}

\subsection{Where the title fails}

\begin{itemize}[leftmargin=*]
  \item \textbf{Intervals:} a memoryless weakly optimal algorithm with $O(1)$ work per task
    (\lean{title_fails_intervals}, Section~\ref{sec:intervals}).
  \item \textbf{Rays} $[n,\infty)\subseteq\mathbb{N}$: a memoryless \emph{optimal} algorithm
    (\lean{theorem2_counterexample}).
  \item \textbf{Axis-aligned boxes} in $\mathbb{R}^d$: the coordinatewise clamp is weakly optimal
    and memoryless (not formalised; it follows from the interval case coordinate by coordinate).
  \item \textbf{Polytopes / Example~1:} weakly optimal CL is in $\Ptime$ via replay and linear
    programming (not formalised).
\end{itemize}

None of these classes is expressive. In each, the reachable feasible sets are structured
(chains, intervals, convex sets).

\begin{center}
\small
\begin{tabularx}{\linewidth}{@{}l Y Y@{}}
\toprule
Claim & Literal Definition~5 & Weak optimality \\
\midrule
``is NP-hard'' & not established (vacuous or trivial) &
  true for clause tasks (\lean{clauses_decide_sat}); false for intervals and polytopes \\
``has perfect memory'' & false (\lean{theorem2_counterexample}) &
  true up to $O(\log N)$ bits for expressive classes (\lean{two_pow_le_card_states},
  \lean{clauses_memory}); false for intervals and rays \\
\bottomrule
\end{tabularx}
\end{center}

\section{Practical implications}\label{sec:implications}

The results are worst-case statements about \emph{task families} with a binary feasibility
criterion. They say nothing about any particular benchmark. They do, however, separate what is
intrinsic to continual learning from what is not.

\subsection{Computation: CL is as hard as the joint problem, and no harder}

There are reductions in both directions between weakly optimal CL and the \emph{offline}
multi-task feasibility problem ``find $\theta\in\bigcap_i\SAT(\Phat_i)$, or report that none
exists''.
\begin{itemize}[leftmargin=*]
  \item \emph{Offline $\to$ CL} (Proposition~\ref{prop:decide}, machine-checked): feed the tasks
    to any weakly optimal algorithm and test the output.
  \item \emph{CL $\to$ offline} (Proposition~\ref{prop:interalg}): store everything (replay) and
    call an offline solver once per task.
\end{itemize}
So the time complexity of weakly optimal CL equals that of joint training, up to a factor $T$
(not formalised). NP-hardness is a property of the joint objective, not of sequential learning.
Where joint training is tractable, for example convex problems such as Example~1, weakly
optimal CL is tractable too, \emph{provided memory is allowed}. Where joint training is already
hard (e.g.\ exact feasibility for non-convex models), CL inherits that hardness and does not add
to it. A CL-specific algorithmic trick cannot beat the offline problem in the worst case.

\subsection{Memory is the real price of learning sequentially}

On expressive task families, any weakly optimal method must keep almost all the information
needed to reconstruct $\SAT_{1:t}$ (Theorem~\ref{thm:count}). That information grows linearly in
the number of tasks, at least while $T\ll2^n$ (Proposition~\ref{prop:horizon}).
\begin{itemize}[leftmargin=*]
  \item \emph{Fixed-size state forces forgetting.} Consider any method whose full state, meaning
    parameters plus auxiliary statistics at the precision actually stored, has a fixed size of
    $B$ bits. On an expressive family it must fail on some satisfiable sequence once
    $T(n-\log_2T)>n+B$ (Corollary~\ref{cor:budget}). This covers regularisation-based methods with
    fixed-size summaries, such as EWC~\cite{EWC}, SI~\cite{SI}, fixed-size variational
    posteriors~\cite{VCL} and fixed-size buffers. Such methods can only avoid forgetting by
    exploiting structure in the task family.
  \item \emph{Replay is necessary in the worst case, and not wasteful.} For clause tasks with
    $T\le2^{n/2}$, replaying the tasks is within a constant factor of the lower bound
    (Section~\ref{sec:horizon}). This gives a theoretical basis for the empirical strength of
    replay~\cite{Rol19}.
\end{itemize}

\subsection{Structure, not the number of tasks, determines memory}

What forces memory is how many pairwise \emph{separated} histories a task family admits: histories
whose feasible sets are not nested and can be told apart by a future task. Neither the number of
tasks nor the dimension of $\Theta$ matters as such.
\begin{itemize}[leftmargin=*]
  \item If new tasks typically \emph{refine} old ones, so that feasible sets form a chain (for
    example a curriculum of tightening requirements), memoryless updates can be optimal (rays).
  \item One-dimensional and axis-aligned (box) constraints need no memory: clamping suffices.
  \item If tasks cut the feasible region in mutually incomparable ways, memory must grow.
\end{itemize}
The separation corollary (\lean{card_le_of_separated}) is a practical tool here. To lower-bound
the memory any no-forgetting method needs on a given task family, exhibit a large family of
pairwise separated histories.

\subsection{Continuous parameters: what ``memory'' should mean}

Counting arguments are vacuous for $\Theta=\mathbb{R}^d$, because a single real number can encode
an entire finite history. Meaningful memory lower bounds for continuous models must therefore be
stated in a finite-precision (bit) model, or must impose regularity, such as continuity, on the
update maps. The set-based Definition~11 of~\cite{KHD20} tried to capture memory without such a
model, and Theorem~2 shows this does not work. Since real implementations store parameters at
finite precision, the finite results above are the relevant ones. Whether a realistic family
(e.g.\ slabs $|y-\theta^\top x|\le\varepsilon$ in $\mathbb{R}^d$, $d\ge2$) forces memory growth
under a bit model is open.

\subsection{Which definitions to use}

\begin{itemize}[leftmargin=*]
  \item Use \emph{weak optimality}. Literal optimality is unattainable whenever two tasks
    conflict (Theorem~\ref{thm:fip}), as with contradictory or noisy labels, which is the usual
    case in practice.
  \item Use genuine equivalence classes $[\theta]$ rather than $E(\theta)$.
  \item State complexity claims with explicit encodings of tasks and parameters. Lemma~1 alone
    does not transfer running times.
\end{itemize}

\section{Suggested corrections to~\texorpdfstring{\cite{KHD20}}{the paper}}\label{sec:erratum}

\begin{enumerate}[leftmargin=*]
  \item Qualify the title, e.g.\ ``Optimal continual learning can require perfect memory and can
    be NP-hard''.
  \item Replace Definition~5(i) by weak optimality (Definition~\ref{def:weak}). Otherwise, add
    the FIP as an explicit hypothesis and drop the hardness section.
  \item Restate Lemma~2 / Supp.~Prop.~1 with a membership test (\lean{lemma2_repaired}).
  \item Theorem~1: drop the polytope case (polynomial unless $\Ptime=\NP$). Keep the tropical
    case with explicit encodings, and add clause tasks (Theorem~\ref{thm:sat}) as a clean
    instance. Example~1 is in $\Ptime$ under the repair.
  \item Lemma~3: state it for the classes $[\theta]$.
  \item Replace Lemma~4, Theorem~2 and Corollary~2 by the separation theorem
    (Theorem~\ref{thm:sep}) and the expressive-class bounds (Theorems~\ref{thm:chain}
    and~\ref{thm:count}).
  \item Example~2: note that it is vacuous under Definition~5, and that its $d=1$ case admits a
    memoryless weakly optimal algorithm (Section~\ref{sec:intervals}).
\end{enumerate}

\section*{Acknowledgements}
\addcontentsline{toc}{section}{Acknowledgements}

We thank Hisham Husain, co-author of the original paper~\cite{KHD20}.

\section*{Use of AI assistance}
\addcontentsline{toc}{section}{Use of AI assistance}

The Lean formalisation, the claim-by-claim audit in the repository and drafts of this note were
produced with the assistance of Claude Code, an AI coding assistant developed by Anthropic.
Every result cited here with a Lean name is checked by Lean's kernel, so its correctness does not
depend on trusting the assistant. That covers the formal statements, the counterexamples and the
bounds. Statements marked \emph{not formalised}, namely the complexity-theoretic claims and the
remarks on boxes and polytopes, rest on the arguments given in the text. So does the arithmetic
comparing the memory bounds with the cost of replay.

\appendix
\section{Map of the formalisation}

\begin{center}
\small
\begin{tabularx}{\linewidth}{@{}l Y@{}}
\toprule
File & Contents \\
\midrule
\leanfile{Basic} & settings, $\SAT$, $\SAT_\Q$, $\SAT_\cap$, CL algorithms, optimality, weak optimality \\
\leanfile{Lemma1} & Lemma 1, its converse, the weak version \\
\leanfile{Hardness} & Lemma 2, Supp.\ Props.\ 1--2, Supp.\ Lemma 1, existence $\iff$ FIP \\
\leanfile{Theorem1} & Theorem 1 (polytopes, tropical), Corollary 1, Example 1 \\
\leanfile{Equivalence} & Definition 8, Lemma 3 counterexample, genuine classes \\
\leanfile{Memory} & Definitions 9--11, Lemma 4, Theorem 2 / Corollary 2 counterexample, separation \\
\leanfile{Intervals} & interval tasks and the memoryless clamp algorithm \\
\leanfile{Title} & existence, SAT reduction, expressive-class memory bounds, \lean{title_clauses} \\
\leanfile{Horizon} & memory after $T$ tasks, forced forgetting under a fixed budget \\
\leanfile{Summary} & verdict tables and \texttt{\#print axioms} for every main result \\
\bottomrule
\end{tabularx}
\end{center}

\end{document}